\documentclass[10pt,twocolumn,letterpaper]{article}

\PassOptionsToPackage{table}{xcolor}
\usepackage[pagenumbers]{cvpr}

\usepackage{iftex}
\ifXeTeX
  \usepackage[no-math]{fontspec}
\fi

\usepackage{array}
\usepackage{booktabs}
\usepackage{tabularx}
\usepackage{amssymb}
\usepackage{xcolor}
\usepackage{colortbl}

\definecolor{cvprblue}{rgb}{0.21,0.49,0.74}
\usepackage[pagebackref,breaklinks,colorlinks,allcolors=cvprblue]{hyperref}
\usepackage[table]{xcolor}

\def\confName{CVPR}
\def\confYear{2027}

\newcommand{\bench}[0]{MatQuant}
\newcommand{\tool}[0]{MatQuant}

\title{MatQuant: A Benchmark and Coding Harness for \\ Quantitative Figure Reading in Materials Science}

\author{%
\parbox{\dimexpr\textwidth-2\tabcolsep\relax}{\centering\large
Zhengding~Hu\textsuperscript{1,*}, Chenyi~Wang\textsuperscript{1,*},
Laisi~Chen\textsuperscript{2,3}, Jinyu~Liu\textsuperscript{4},
Kuntal~Talit\textsuperscript{5},\\
Samah~Mustafa~Alawfi\textsuperscript{4},
Haseeb~Ahmad\textsuperscript{5},
Tharushi~N~K~E~Ekanayake~Mudiyanselage\textsuperscript{5},\\
Zhengyi~Bian\textsuperscript{2}, Aaditya~Jagtap\textsuperscript{2},
Kian~Parikh\textsuperscript{2}, Zhen~Wang\textsuperscript{6},\\
Elizabeth~A.~Nowadnick\textsuperscript{5}, Luis~A~Jauregui\textsuperscript{4},
Archana~Raja\textsuperscript{7,3,2}, Yufei~Ding\textsuperscript{1}\\[8pt]
{\normalsize
\textsuperscript{1}University of California, San Diego\\
\textsuperscript{2}University of California, Berkeley\\
\textsuperscript{3}Lawrence Berkeley National Lab\\
\textsuperscript{4}University of California, Irvine\\
\textsuperscript{5}University of California, Merced\\
\textsuperscript{6}University of Texas at Arlington\\
\textsuperscript{7}Kavli Energy NanoScience Institute, University of California, Berkeley\\[5pt]
{\small\textsuperscript{*}These authors contributed equally.}}%
}%
}

\begin{document}
\maketitle
\begin{abstract}

Vision-language models (VLMs) have demonstrated strong semantic understanding of scientific figures, but still struggle with precise numerical measurements. We present MatQuant, a benchmark and coding harness for quantitative figure reading in materials science. The benchmark contains 800 figure–question pairs from 383 published papers, covering diverse figure structures and measurement tasks. We construct the benchmark by matching scientific figures with author-reported quantitative conclusions, providing source-grounded answers and question-specific precision requirements. To improve measurement reliability, we further introduce a coding harness with Plan-Measure-Verify stages. The harness identifies visual elements, generates Python code for numerical measurements with self-checking, and independently verifies results using diagnostic images. Experiments across multiple models show clear improvements in numerical accuracy. %

\end{abstract}

\section{Introduction}
\label{sec:intro}

Large language model (LLM) agents are increasingly used in materials research~\cite{van2026survey}. An important capability for these materials research agents is quantitative figure reading. For example, when extracting knowledge from the literature, the complete quantitative information is often available only in figures rather than explicitly reported in the text~\cite{polak2024matknowledge, chiang2024llamp}. During autonomous materials research~\cite{boiko2023alab2, hu2026tritondft}, computational simulations and laboratory experiments often produce visual outputs, such as calculated Raman spectra and experimental microscopy images. Agents must accurately interpret these figures and extract the key properties needed for subsequent research decisions.

\begin{figure}
    \centering
    \includegraphics[width=\linewidth]{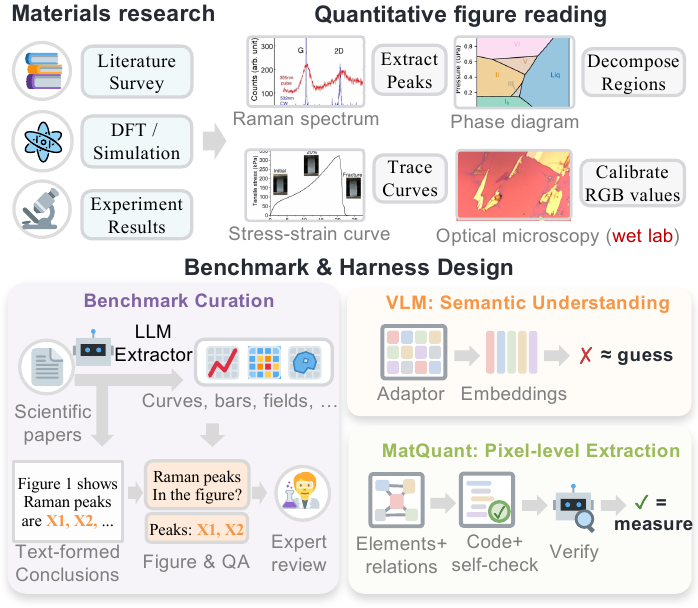}
    \caption{Overview of quantitative figure reading in materials science and the benchmark and harness design of \bench{}.}
    \label{fig:fig_intro}
\end{figure}

\begin{table*}[t]
\centering
\caption{Comparison with figure QA benchmarks.}
\label{tab:benchmark_comparison}
\begingroup
\definecolor{benchsection}{RGB}{219,230,241}
\definecolor{benchstripe}{RGB}{247,249,252}
\setlength{\tabcolsep}{3.0pt}
\renewcommand{\arraystretch}{1.12}
\fontsize{8}{9.6}\selectfont
\newcommand{\bcno}{\ensuremath{\times}}
\begin{tabularx}{\textwidth}{@{}>{\raggedright\arraybackslash}p{0.07\textwidth}*{6}{>{\centering\arraybackslash}X}>{\centering\arraybackslash}p{0.14\textwidth}@{}}
\toprule[1.1pt]
 & \textbf{ChartQA}\newline\cite{masry2022chartqa}
 & \textbf{CharXiv}\newline\cite{wang2024charxiv}
 & \textbf{SFE}\newline\cite{zhou2026sfe}
 & \textbf{MaCBench}\newline\cite{alampara2025macbench}
 & \textbf{MatCha}\newline\cite{lai2025matcha}
 & \textbf{PlotGround}\newline\cite{zhang2026plotground}
 & \textbf{MatQuant}\newline\textbf{(Ours)} \\
\midrule
\rowcolor{benchsection}
\multicolumn{8}{@{}l}{\strut\textbf{\textit{Benchmark coverage}}} \\
\rowcolor{benchstripe}
Structures & Curves, bars & Curves, bars,\newline fields & Curves, bars, fields, cross-panel & Curves,\newline fields & Curves, fields,\newline regions & Curves, bars & \textbf{Curves, bars, fields,\newline regions, cross-panel} \\
Operations & Extract & Identify,\newline compare & Identify,\newline compare & Identify,\newline extract & Identify & Extract & \textbf{Identify, extract, \newline compare,  calibrate,\newline trace, segment, fit} \\

\rowcolor{benchsection}
\multicolumn{8}{@{}l}{\strut\textbf{\textit{Answers}}} \\
\rowcolor{benchstripe}
Format & Short text & Short data & Choice, text & Choice & Choice & Number & \textbf{Number, text} \\
Gold source & Annotators & Annotators & Experts & Experts & Experts & Source tables & \textbf{Reported values, source data} \\
\rowcolor{benchstripe}
Tolerance & Shared 5\% & LLM judge & LLM judge & 1\% to 5\% & --- & Shared 5\% & \textbf{Per QA} \\
Leakage control & \bcno & \bcno & \bcno & \bcno & Printed values & Printed values & \textbf{Printed values,\newline domain knowledge} \\
\bottomrule[1.1pt]
\end{tabularx}
\endgroup
\end{table*}

Quantitative figure reading in materials science presents two challenges: diverse figure structures and high numerical precision requirements. Materials figures range from single- and multiple-curve plots to two-dimensional fields and region maps, requiring different measurement procedures to extract critical information. Meanwhile, small numerical errors can change conclusions. For example, energy differences of tens of meV per atom can distinguish stable from metastable materials~\cite{sun2016thermodynamic}, while Raman peak shifts of a few cm$^{-1}$ can indicate strain or charge doping~\cite{lee2012optical}.

Existing benchmarks for scientific figure understanding primarily evaluate semantic-level understanding, such as describing figure elements or identifying trends~\cite{masry2022chartqa, wang2024charxiv, xu2026polychartqa, wu2026scifigbench}. These evaluations provide limited assessment of precise numerical extraction. Recent benchmarks have further evaluated numerical reading through plotted-value extraction and axis-calibrated curve reconstruction~\cite{xia2025chartx, zhang2026plotground, liang2026matdeplot}. However, these benchmarks largely focus on chart digitization, with limited coverage of more complex measurements, such as region segmentation and color-scale calibration.

To address these gaps, we introduce \bench{}, a benchmark for evaluating quantitative figure reading in materials science. \bench{} contains 800 figure–question pairs from 383 published scientific papers, covering diverse figure structures and quantitative measurement tasks. As shown in Figure~\ref{fig:fig_intro}, we use an LLM-assisted pipeline to match figures with quantitative conclusions reported in the papers and generate questions with source-grounded answers and numerical precision requirements. Domain experts further review each question to validate the correctness and quality of the annotations. \bench{} spans $>10$ primary research topics and 6 quantitative skill categories, with each question assigned an expert-rated difficulty level from 1 to 5.

Our evaluation on \bench{} reveals limitations in existing vision-language models and agents. Even the best-performing one-shot VLM, GPT-6.1 Terra, exhibits a mean relative error of 4.83\%, with a P99 error of 52.76\%. This may be because visual tokenization~\cite{radford2021clip, liu2023llava} may lose fine-grained pixel information required for precise measurements. Existing VLM agents~\cite{fu2025refocus, zhang2026chartool, hu2024sketchpad, wang2026vagen} improve figure understanding through operations and vision tools. These tools can improve reading accuracy, but agents often fall back to visual estimates or measure incorrect targets without verification when handling complex scientific figures.

To this end, we further present a harness system, which treats quantitative figure reading as a coding task rather than visual estimation. We organize the workflow into \textit{Plan-Measure-Verify} stages. Plan identifies the visual elements and defines their roles and relations. Measure generates and executes Python code to extract values, with self-checks to catch inconsistencies and implausible results. Verify independently examines the diagnostic image against the original figure to detect further measurement errors.

Our evaluation shows that the proposed harness consistently improves quantitative figure reading across different models. With the best-performing GPT-6.1 Terra, our harness reduces the mean relative error to 2.74\% and P99 error to 39.18\%. We also evaluate the contributions of individual harness components and analyze representative failures. We further demonstrate \tool{}'s applicability to real experimental data through optical microscopy images, achieving feasible flake thickness estimation and region segmentation.

\begin{figure*}[!t]
    \centering
    \includegraphics[width=0.98\linewidth]{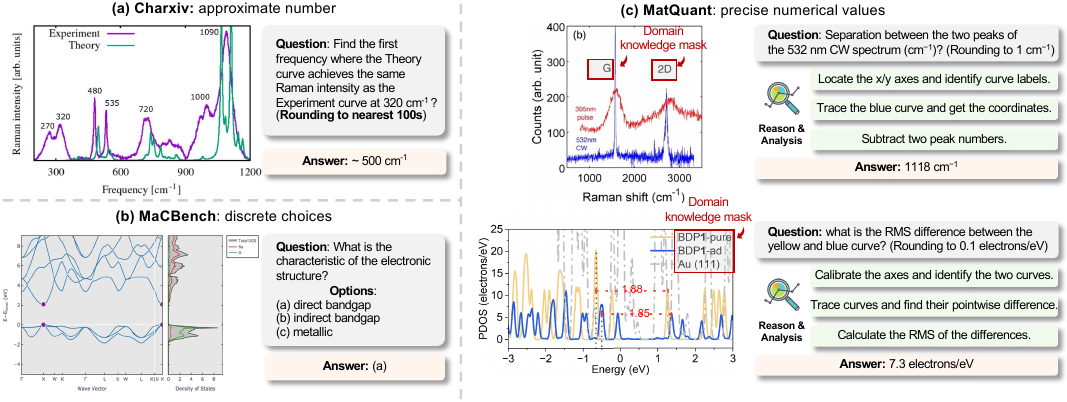}
    \caption{Comparison of question examples across different benchmarks. (a) General figure benchmarks~\cite{wang2024charxiv} and (b) domain-specific benchmarks~\cite{alampara2024macbench} focus on approximate numerical reading or semantic understanding through discrete choices. In contrast, (c) \bench{} emphasizes precise numerical extraction from materials science figures, requiring accurate localization, calibration, and numerical analysis.}
    \label{fig:bench_intro}
\end{figure*}

\section{Background and Related Work}

\subsection{Figure Reading in Materials Science}
\label{sec: mat figure}

Quantitative figure reading in materials science requires handling complex visual structures and high numerical precision. For example, X-ray diffraction patterns require distinguishing overlapping peaks to measure their widths, while phase diagrams require identifying region boundaries. Numerical accuracy is critically important. Energy differences of tens of meV per atom can distinguish stable from metastable materials~\cite{sun2016thermodynamic}, while Raman peak shifts of a few cm$^{-1}$ can indicate strain or charge doping~\cite{lee2012optical}. Errors in visual localization or axis calibration can therefore change the physical interpretation of measurements.

\subsection{Figure Reading Benchmarks}

Numerous figure reading benchmarks evaluate models' ability to understand visual content. General chart benchmarks assess numerical lookup, comparison, and arithmetic reasoning on collected or synthetic charts~\cite{masry2022chartqa, xia2025chartx, xu2023chartbench}. Scientific figure benchmarks extend these evaluations to research figures through annotated question-answer pairs~\cite{wang2024charxiv, methani2020plotqa, roberts2024scifibench, wu2026scifigbench, li2024mmsci, yue2024mmmu, zhou2026sfe}. Domain-specific benchmarks further evaluate chemistry and materials figures through multiple-choice and numerical questions~\cite{alampara2025macbench, lai2025matcha}. However, these benchmarks provide limited assessment of whether models can accurately extract values needed in scientific research.

Figure~\ref{fig:bench_intro} compares representative questions from existing benchmarks and our benchmark design. Although existing benchmarks also include numerical questions, they often require only approximate readings or discrete decisions. For example, CharXiv (a) asks for a value rounded to the nearest hundred, while MaCBench (b) evaluates the electronic structure through bandgap classification rather than its precise magnitude. In contrast, \bench{} requires precise numerical extraction at the pixel level, often involving measurements that cannot be directly read from the figure.

A recent benchmark, PlotGround~\cite{zhang2026plotground}, focuses on recovering individual plotted values rather than measuring scientific properties. It constructs ground truth from author-released source tables, with large proportions of questions drawn from bar and scatter plots. In contrast, \bench{} evaluates physical quantities reported in scientific conclusions, often requiring multi-step measurements beyond value extraction. For example, determining a band gap requires fitting and extrapolating an absorption edge, while measuring a phase region requires identifying its boundaries and calculating its area. \bench{} thus covers more complex figure structures and required measurement operations.

\subsection{VLM Agents and Limitations}

\noindent\textbf{Direct reading by VLMs.}
VLMs encode images into visual tokens~\cite{radford2021clip, liu2023llava} and estimate numerical values as text rather than measuring pixels. Visual grounding models~\cite{xiao2024florence, jiang2026detect, deitke2025molmo} improve object localization through predicted points or bounding boxes. However, these predictions do not guarantee accurate alignment with the underlying image pixels, limiting their reliability for precise measurements.

\noindent\textbf{Thinking with images.}
Recent visual agents improve visual reasoning through intermediate image operations. Training-free methods use visual annotations~\cite{hu2024sketchpad, fu2025refocus}, while reinforcement learning methods introduce cropping, zooming, and visual grounding~\cite{zheng2026deepeyes, zhao2026pyvision, hou2026codev, lu2026thinkingwithvisual}. VAGEN further introduces structured visual states~\cite{wang2026vagen}. However, these approaches primarily improve visual identification and localization rather than precise pixel-level measurements.

\noindent\textbf{Tool-based visual agents.} Visual programming agents compose detection and segmentation modules~\cite{gupta2023visprog, suris2023vipergpt}. Chart agents provide predefined tools for axis and element extraction~\cite{kaur2025chartagent, wang2026chartagent}, while CharTool combines image cropping with code execution~\cite{zhang2026chartool}. However, predefined tools lack flexibility for diverse materials figures, and successful code execution does not guarantee correct measurements. In contrast, \tool{} generates task-specific measurement code with structured element identification, numerical self-checking, and independent verification.

\section{Benchmark Design}

\subsection{Curation Details}
\label{sec:curation}

\noindent\textbf{Source corpus.}
We collect figures from open-access, peer-reviewed articles, primarily from \textit{Nature Communications}, \textit{Scientific Reports} and \textit{arXiv}.  %
The released set contains 800 figure--question pairs drawn from 383 papers.

\noindent\textbf{Curation pipeline and ground truth.}
We construct the benchmark using an LLM-assisted pipeline powered by GPT-5.6 Sol. The pipeline extracts quantitative conclusions from paper text or figure captions, matches them to corresponding figures, and generates questions grounded in these reported values. Each question is checked to ensure that its answer can be independently extracted from the figure without relying on the text. Grounding questions in author-reported conclusions reduces the risk of LLM hallucinations. Ground-truth values are taken directly from reported results or supplementary data rather than visual estimates, avoiding annotation errors. The reported numerical precision further guides question-specific tolerances instead of imposing a uniform threshold.

\noindent\textbf{Domain-independent question format.}
We design questions based on explicit figure information to minimize reliance on domain knowledge. For example, we ask where the linear extrapolation of an absorption edge intersects the baseline rather than asking for the optical band gap. This focuses evaluation on quantitative figure reading, although some questions still require basic scientific knowledge.

Domain knowledge may also leak answers through material identity. For example, models may recall known Raman peak positions without reading the figure. To prevent this, we replace material names, chemical formulas, and identifying labels with generic references in questions. We also mask numerical values printed in the figure, so that answers cannot be read directly from text.

\providecommand{\sbar}[2]{\textcolor[HTML]{#1}{\rule{\dimexpr #2mm*11/20\relax}{1.1ex}}}
\begin{table}[t]
\centering
\footnotesize
\setlength{\tabcolsep}{3pt}
\renewcommand{\arraystretch}{1.08}
\caption{Topic distribution in \bench{}.}
\label{tab:benchmark_stats}
\begingroup
\definecolor{benchsection}{RGB}{219,230,241}
\definecolor{benchstripe}{RGB}{247,249,252}
\begin{tabular}{@{}l r r l@{}}
\toprule
\textbf{Topic} & \textbf{Number} & \textbf{\%} & \\
\midrule
\rowcolor{benchsection}
\strut\textbf{\textit{Materials science}} & \textbf{563} & \textbf{70.4} & \\
\rowcolor{benchstripe}
\quad Optoelectronic \& luminescent materials & 121 & 15.1 & \sbar{4C78A8}{15.1}\\
\quad Structural \& mechanical materials      &  93 & 11.6 & \sbar{4C78A8}{11.6}\\
\rowcolor{benchstripe}
\quad Magnetic \& quantum materials           &  89 & 11.1 & \sbar{4C78A8}{11.1}\\
\quad Energy \& thermal materials             &  83 & 10.4 & \sbar{4C78A8}{10.4}\\
\rowcolor{benchstripe}
\quad Phase diagrams \& high pressure         &  57 &  7.1 & \sbar{4C78A8}{7.1}\\
\quad Plasmonics \& photonics                 &  54 &  6.8 & \sbar{4C78A8}{6.8}\\
\rowcolor{benchstripe}
\quad Ferroelectric \& dielectric materials   &  41 &  5.1 & \sbar{4C78A8}{5.1}\\
\quad Two-dimensional materials \& surfaces   &  25 &  3.1 & \sbar{4C78A8}{3.1}\\
\rowcolor{benchsection}
\strut\textbf{\textit{Other fields}} & \textbf{237} & \textbf{29.6} & \\
\rowcolor{benchstripe}
\quad Biology \& biochemistry                 & 101 & 12.6 & \sbar{BDB6AD}{12.6}\\
\quad Environmental \& Earth sciences         &  57 &  7.1 & \sbar{BDB6AD}{7.1}\\
\rowcolor{benchstripe}
\quad General physics                         &  39 &  4.9 & \sbar{BDB6AD}{4.9}\\
\quad Medicine                                &  21 &  2.6 & \sbar{BDB6AD}{2.6}\\
\rowcolor{benchstripe}
\quad Engineering, astronomy \& chemistry     &  19 &  2.4 & \sbar{BDB6AD}{2.4}\\

\bottomrule
\end{tabular}
\endgroup
\end{table}

\noindent\textbf{Numerical precision and tolerance.}
Gold answers retain the precision reported in their sources, and derived quantities are computed without intermediate rounding. Each question has an absolute tolerance $\tau$ based on how precisely its answer can be recovered from the figure. For region areas, we estimate $\tau$ by shifting the target boundaries inward and outward by a fixed pixel margin (typically 5 pixels) and taking the larger area deviation. For other measurements, curators estimate uncertainty from image resolution, axis calibration, line thickness, and feature localization, with additional consideration of interpolation and numerical calculations. Each tolerance is documented and reviewed by domain experts to ensure appropriate error thresholds.

\noindent\textbf{Pixel-level recoverability.}
For 300 questions whose gold answers are derived from author-deposited source data, we independently reconstruct the answers from figure images using code, without access to the source data. All 300 questions (100\%) satisfy the question-specific tolerance $\tau$, with a median deviation of $0.16\tau$. For questions constructed from author-reported conclusions, curators verify that the answers can be derived from the figures and document supporting evidence. Domain experts further review the figures and gold answers to visual recoverability.

\noindent\textbf{Expert review.}
Our team includes eight reviewers with backgrounds in materials science, including three undergraduate or master's students and five postdoctoral researchers. Each reviewer is responsible for approximate 100 questions using a standardized form containing the figure, question, gold answer, tolerance, source passage, and derivations. Reviewers independently verify the gold answers against the original papers or source data and propose corrections when necessary. They also assess and adjust tolerances based on measurement uncertainty. Finally, reviewers rate question difficulty from 1 to 5 using the predefined criteria in Table~\ref{tab:difficulty_rubric}.

\begin{table}[t]
\centering
\begingroup
\definecolor{benchstripe}{RGB}{247,249,252}
\setlength{\tabcolsep}{4pt}
\renewcommand{\arraystretch}{1.08}
\footnotesize
\caption{Difficulty levels and distribution of \bench{}.}
\label{tab:difficulty_rubric}

\begin{tabularx}{\columnwidth}{
@{}c >{\raggedright\arraybackslash}X r l@{}
}
\toprule
\textbf{Level} & \textbf{Difficulty criteria} &
\textbf{\%} & \\
\midrule
\rowcolor{benchstripe}
1 & Read clearly labeled values or locate a
single feature without visual ambiguity.
& 14.9 & \sbar{579A91}{14.9} \\

2 & Identify a target among clearly separated
features or perform a simple calculation.
& 23.4 & \sbar{579A91}{23.4} \\

\rowcolor{benchstripe}
3 & Distinguish overlapping features or combine
readings from different parts of a figure.
& 23.6 & \sbar{579A91}{23.6} \\

4 & Extract curves or regions with unclear
boundaries or perform linked calculations.
& 16.0 & \sbar{579A91}{16.0} \\

\rowcolor{benchstripe}
5 & Resolve highly ambiguous targets or perform multi-stage measurements with intermediate calculations.
& 22.1 & \sbar{579A91}{22.1} \\

\bottomrule
\end{tabularx}
\endgroup
\end{table}

\begin{figure*}[!t]
    \centering
    \includegraphics[width=\linewidth]{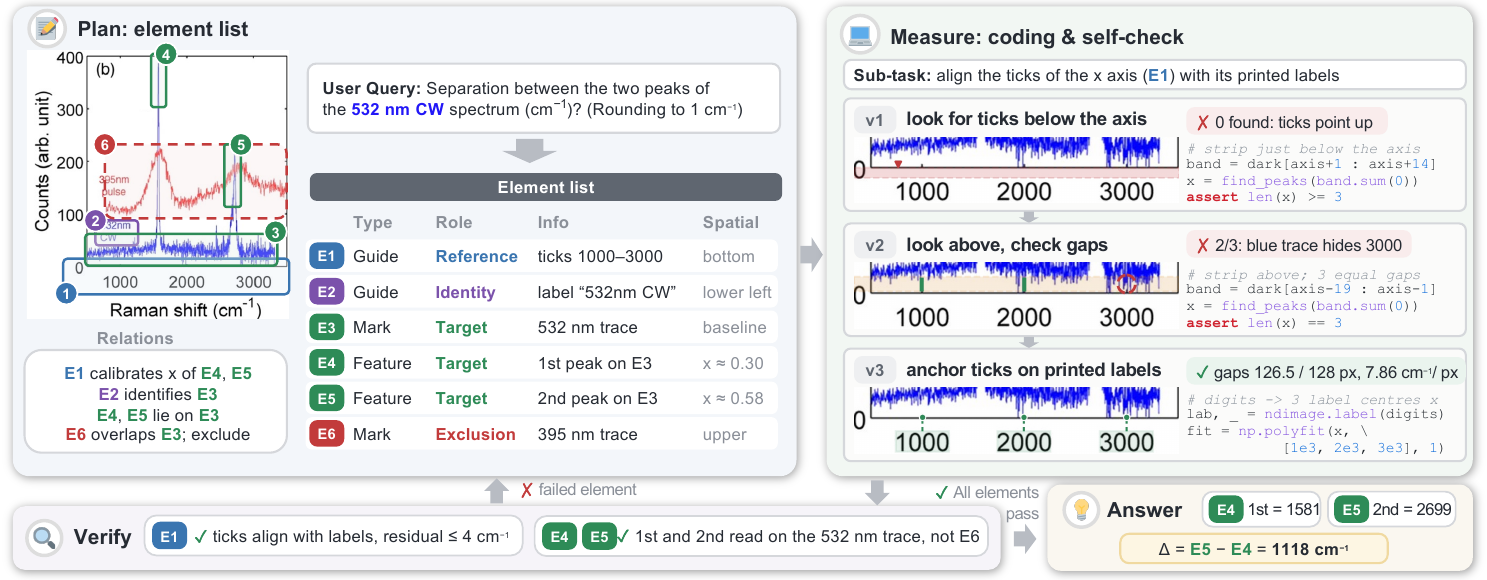}
    \caption{\textbf{Overview of the element-guided figure reading harness design.} Given a Raman peak-separation question, the Plan stage identifies the elements and their information records. The Measure stage generates Python code to locate and measure these elements, revising the code based on execution feedback and diagnostic images. The Verify stage independently checks whether the measured elements match the original figure and question before reasoning and returning the final answer.}
    \label{fig:workflow}
\end{figure*}

\subsection{Benchmark Statistics}

\noindent\textbf{Research domains.}
\bench{} covers a broad range of scientific research, with a focus on materials science. As shown in Table~\ref{tab:benchmark_stats}, the benchmark contains 800 figure-question pairs from 383 published papers, covering $>$ 10 research topics. Materials-related research contributes 563 pairs (70.4\%), covering widely studied materials properties and phenomena, including optical and electronic properties, mechanical behavior, magnetism, thermal properties, and phase transitions. The remaining 237 pairs (29.6\%) extend the benchmark to other scientific disciplines like biology and environmental science.

\noindent\textbf{Difficulty distribution.}
We assess question difficulty based on visual interpretation, numerical reasoning, and measurement workflow. Each dimension is rated independently by domain experts on a five-level scale, with the highest rating determining the overall difficulty. Table~\ref{tab:difficulty_rubric} presents the difficulty criteria and distribution. Among the 800 questions, 61.8\% are at level 3 or above, including 38.1\% at levels 4--5.

\noindent\textbf{Quantitative skills.}
\bench{} evaluates diverse figure-reading skills, including locating peaks, measuring widths and areas, reading two-dimensional maps, fitting curves, calculating statistics and integrals, and comparing plotted values. Many questions require combining these skills. For example, measuring the area of a phase region requires identifying its boundaries, calibrating the axes, and calculating the enclosed area.

\section{Harness System Design}

\begin{table*}[t]
\centering
\caption{Performance of one-shot VLMs, existing agents, and MatQuant. $\tau$ denotes the question-specific error tolerance. P90 and P99 are the 90th and 99th percentiles of absolute relative error. Success rates at $\tau/4$ and $\tau/10$ are calculated over 661 eligible questions, excluding non-numerical-answer questions. For Visual Sketchpad, ReFocus, and CharTool, we integrate their tool protocols with the GPT backbones.}
\label{tab:error}
\small
\setlength{\tabcolsep}{3pt}
\renewcommand{\arraystretch}{1.10}
\scalebox{0.95}{
\begin{tabular*}{\textwidth}{@{\extracolsep{\fill}}lrrrrrr@{}}
\toprule
Model & \multicolumn{3}{c}{Success (\%) $\uparrow$}
      & \multicolumn{3}{c}{Relative error (\%) $\downarrow$} \\
\cmidrule(lr){2-4} \cmidrule(lr){5-7}
      & $1\tau$ & $\tau/4$ & $\tau/10$ & Mean & P90 & P99 \\
\midrule
\rowcolor{gray!15}
\multicolumn{7}{l}{\textit{One-shot answer}} \\
GPT-6 Luna             & 84.12 & 45.54 & 29.65 & 11.40  & 25.00  & 114.20 \\
GPT-6.1 Terra          & 94.12 & 63.99 & 41.75 & 4.83   & 12.40  & 52.76 \\
GPT-6.1 Sol            & 92.62 & 61.27 & 36.76 & 5.95   & 13.98  & 65.11 \\
Claude Haiku 5.5       & 79.38 & 44.02 & 27.99 & 11.35 & 26.87 & 122.89 \\
Claude Sonnet 5.5      & 82.50 & 46.14 & 28.74 & 10.85 & 24.99 & 102.23 \\
Claude Opus 5.5        & 89.50 & 54.46 & 34.95 & 6.29 & 15.10 & 61.34 \\
DeepSeek-V4.1-Flash     & 55.50 & 22.09 & 14.98 & 255.21 & 87.61 & 475.58 \\
Gemini 4 Carbon                & 92.12 & 66.41 & 42.06 & 5.90 & 9.09 & 56.27 \\
Qwen3-VL-8B            & 37.75 & 13.31 & 10.14 & 261.34 & 125.43 & 834.98 \\
Qwen3.8-27B            & 65.50 & 28.14 & 17.55 & 24.65  & 46.43  & 259.86 \\
Gemma-4-12B            & 64.25 & 28.14 & 16.79 & 25.59  & 55.19  & 342.15 \\
Gemma-4-31B            & 62.75 & 24.51 & 15.43 & 23.51  & 50.10  & 236.21 \\
CodeV-RL                       & 31.12 & 10.29 & 7.72 & 1997.68 & 174.36 & 2376.52 \\
ReFocus-FT (Phi-3.5-Vision)    & 22.50 & 6.05 & 4.69 & 738.70 & 332.58 & 5380.46 \\
\midrule
\rowcolor{gray!15}
\multicolumn{7}{l}{\textit{Coding / VLM agent}} \\
Codex (GPT-6.1-Sol xhigh)                  & 93.62 & 62.33 & 39.64 & 4.34 & 9.53 & 44.42 \\
Claude Code (Opus-5.5 xhigh)            & 97.00 & 79.12 & 55.98 & 4.38 & 6.37 & 49.49 \\
Visual Sketchpad (GPT-6 Luna)  & 86.00 & 52.04 & 35.55 & 11.01 & 21.34 & 103.59 \\
Visual Sketchpad (GPT-6.1 Terra)  & 97.12 & 74.13 & 49.02 & 3.40 & 7.20 & 46.40 \\
ReFocus (GPT-6 Luna)           & 83.00 & 45.84 & 29.80 & 9.65 & 25.96 & 93.07 \\
ReFocus (GPT-6.1 Terra)           & 93.12 & 63.09 & 42.21 & 4.24 & 10.00 & 49.55 \\
CharTool (GPT-6 Luna)           & 87.88 & 57.64 & 35.40 & 7.86 & 15.91 & 99.24 \\
CharTool (GPT-6.1 Terra)           & 94.38 & 74.58 & 49.92 & 3.39 & 6.86 & 52.48 \\
\midrule
\rowcolor{gray!15}
\multicolumn{7}{l}{\textit{Our framework}} \\
\bench{} (GPT-6 Luna)    & 96.38          & 72.62          & 52.65          & 3.16          & 7.00          & \textbf{37.84} \\
\bench{} (GPT-6.1 Terra) & \textbf{97.62} & \textbf{79.88} & \textbf{57.49} & \textbf{2.74} & \textbf{5.11} & 39.18 \\
\bench{} (Haiku 5.5)    & 88.38 & 65.81 & 47.96 & 4.37 & 8.22 & 53.83 \\
\bench{} (Sonnet 5.5)   & 94.75 & 73.83 & 51.29 & 3.03 & 7.39 & 39.00 \\
\bottomrule
\end{tabular*}
}
\par\vspace{4pt}
\begin{minipage}{\textwidth}
\end{minipage}
\end{table*}

Our harness organizes quantitative figure reading around structured visual elements through a \textit{Plan-Measure-Verify} workflow, as shown in Figure~\ref{fig:workflow}. Plan identifies the elements and defines their measurement requirements. Measure generates and executes Python code to extract numerical values from image pixels. Verify independently checks the measurements and provides further feedback for revision.

\noindent\textbf{Elements and structured information.}
Existing visual agents use points, bounding boxes, and image crops to ground visual reasoning~\cite{lu2026thinkingwithvisual, hu2024sketchpad, zheng2026deepeyes, fu2025refocus}. However, these primitives indicate where to look without specifying how visual elements should be measured and combined. Our harness represents each element with four attributes:

\begin{itemize}
\item \textit{Element type:} The visual object to identify, classified as a guide (axis ticks, legends, or colorbars), a mark (curves or regions), or a feature (peaks or boundaries).
\item \textit{Element role:} How each element is used: to calibrate coordinates, identify the correct target, provide a measurement, or exclude irrelevant objects.
\item \textit{Measurement information:} The physical quantity to measure, its unit, and the method used to compute it from the identified elements. Methods can include identifying peak positions, measuring the full width at half maximum, fitting curves, or calculating region areas.
\item \textit{Spatial location:} The location and geometry of each element in the figure. It starts with an approximate location from visual inspection, is refined through code-based measurement, and is checked during verification.
\end{itemize}

We further record relationships between elements, including identification, calibration, containment, and exclusion. These relationships specify which elements to measure and how their measurements are connected.

\noindent\textbf{Plan: element identification.}
The model identifies the required elements, their approximate locations, and their relationships. It then specifies measurement targets and criteria. The plan remains fixed during measurement attempts to prevent unintended changes to the original targets.

\noindent\textbf{Measurement: from vision to pixels.}
Visual grounding provides approximate locations but cannot guarantee pixel-level precision~\cite{deitke2025molmo, bai2025qwen3vl, lu2026thinkingwithvisual, jiang2026detect}. We therefore generate task-specific Python code to analyze the original image pixels. For example, for axis calibration, the code locates axis lines and ticks, then maps pixel coordinates to labeled values. For region measurement, it segments the target region and calculates its area. Each program produces diagnostic images and performs numerical self-checks to detect inconsistencies and implausible results. The agent revises its code using this feedback. In Figure~\ref{fig:workflow}, the initial code misses upward-pointing axis ticks. A second attempt misses a tick obscured by a curve. The agent then locates the printed tick labels and uses their spacing to calibrate the axis.

\noindent\textbf{Verification: independent review.}
Numerically consistent results may still come from incorrect visual elements. An independent verifier examines the original figure, question, measurement plan, executed code, and diagnostic images. It checks target identification, calibration references, excluded elements, and consistency with the plan. Detected errors are returned as feedback for further revision.

\begin{figure}[t]
    \centering
    \includegraphics[width=0.9\linewidth]{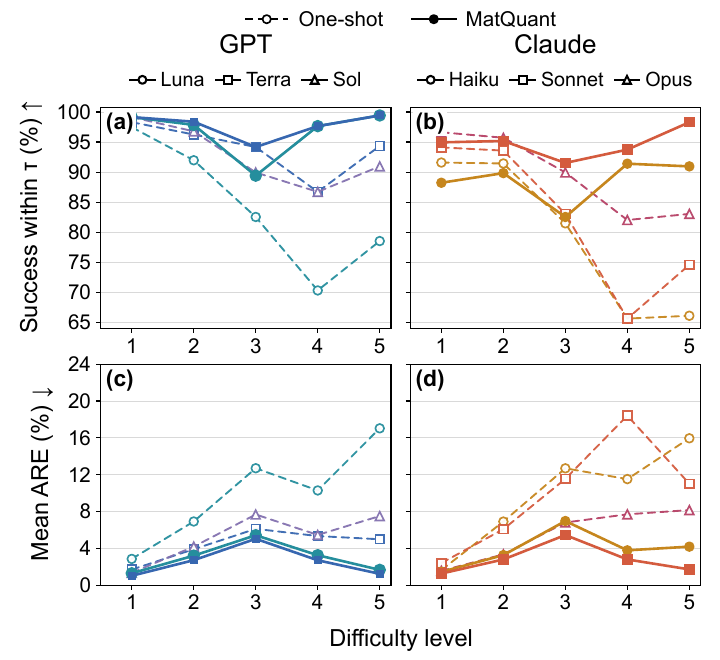}
    \caption{Success rate at the benchmark tolerance (top) and mean relative error (bottom) across five difficulty levels.}
    \label{fig:difficulty_data}
\end{figure}

\section{Evaluation}

\subsection{Benchmark evaluation}

Table~\ref{tab:error} compares one-shot VLMs, existing agents, and \bench{} under different numerical tolerances. At the standard tolerance $\tau$, success measures whether the model reaches the correct answer, including numerical measurements and qualitative conclusions derived from figure reading. Among the 800 questions, 139 require measuring and comparing values to reach qualitative conclusions. We further evaluate $\tau/4$ and $\tau/10$ on the remaining 661 numerical questions to probe the limits of numerical precision. One-shot methods directly answer questions from figures without external tools. VLMs achieve high success rates under the standard criterion but show weaker performance under stricter precision requirements. GPT-6.1 Terra achieves 94.12\% success at $\tau$ and 41.75\% at $\tau/10$. Its mean relative error of 4.83\% and P99 error of 52.76\% reveal numerical inaccuracies despite high standard-tolerance accuracy.

Existing visual and coding agents improve numerical accuracy, but their effectiveness varies across methods and large errors persist. Visual Sketchpad and CharTool generally reduce mean errors, while ReFocus provides limited improvements in success rates. General-purpose coding agents achieve stronger results, but still exhibit considerable tail errors. These results suggest that tool access alone does not guarantee reliable numerical measurements.

\bench{} consistently improves numerical precision across all four evaluated backbones, with particularly large gains for weaker models. With GPT-6.1 Terra, mean relative error decreases from 4.83\% to 2.74\%, while P99 drops from 52.76\% to 39.18\%. The improvements also persist under stricter tolerances. Moreover, the performance gap between weaker and stronger backbones narrows, indicating more consistent performance across models with the structured measurement workflow.

\noindent \textbf{Comparison across difficulty levels and task types.}
Figure~\ref{fig:difficulty_data} compares performance across five difficulty levels. \tool{} achieves the largest gains at levels 4--5 across all four backbones. At level 4, Sonnet's success rate increases from 65.62\% to 93.75\%, while its mean relative error decreases from 18.41\% to 2.80\%. Gains are smaller at levels 1--2, where one-shot models already achieve high accuracy.

Error trends are not strictly monotonic, with a peak at level 3 and occasional regressions. Ambiguous curves or regions can lead to incorrect target selection despite accurate numerical calculations. In contrast, higher-rated questions may involve complex calculations with clearly defined targets, making them easier for code-based measurement. This suggests that vision-based coding and direct visual reading face different difficulties, particularly in handling visual ambiguity versus numerical complexity.

\begin{figure}[t]
    \centering
    \includegraphics[width=\linewidth]{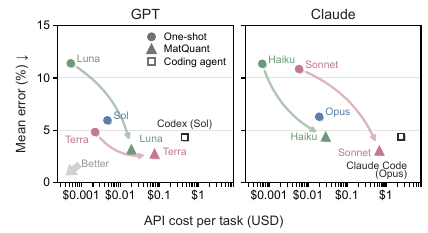}
    \caption{Accuracy-cost tradeoff across GPT and Claude models.}
    \label{fig:acc-cost}
\end{figure}

\begin{table}[t]
\centering
\caption{Ablation of the three components. Accuracy is reported at tolerance $\tau$.
Mean, P90, and P99 are relative errors (\%).}
\label{tab:ablation}
\small
\begin{tabular}{lcccc}
\toprule
Configuration
& $\tau$ $\uparrow$
& Mean $\downarrow$
& P90 $\downarrow$
& P99 $\downarrow$ \\
\midrule
\rowcolor{gray!15}
\multicolumn{5}{l}{\textit{GPT-6 Luna}} \\
ReAct coding agent
& 80.50 & 9.95 & 21.50 & 96.35 \\
+ Elements
& 83.88 & 5.32 & 14.73 & 63.40 \\
+ Self-check
& 90.00 & 5.22 & 11.93 & 60.48 \\
+ Independent verification
& \textbf{96.38} & \textbf{3.16}
& \textbf{7.00} & \textbf{37.84} \\
\midrule
\rowcolor{gray!15}
\multicolumn{5}{l}{\textit{GPT-6.1 Terra}} \\
ReAct coding agent
& 96.62 & 2.98 & 6.59 & 42.11 \\
+ Elements
& 96.75 & 3.00 & 6.98 & 43.49 \\
+ Self-check
& 96.62 & 2.89 & 6.47 & 42.79 \\
+ Independent verification
& \textbf{97.62} & \textbf{2.74}
& \textbf{5.11} & \textbf{39.18} \\
\midrule
\rowcolor{gray!15}
\multicolumn{5}{l}{\textit{Haiku 5.5}} \\
ReAct coding agent
& 73.62 & 5.55 & 15.07 & 53.87 \\
+ Elements
& 73.62 & 5.37 & 13.10 & 61.27 \\
+ Self-check
& 86.25 & 4.79 & 12.52 & 59.68 \\
+ Independent verification
& \textbf{88.38} & \textbf{4.37}
& \textbf{8.22} & \textbf{53.83} \\
\bottomrule
\end{tabular}
\end{table}

\noindent \textbf{Per-request cost.} Figure~\ref{fig:acc-cost} compares the accuracy and API cost of one-shot, \tool{}, and general-purpose coding agents. \tool{} improves numerical accuracy with additional computation, increasing token consumption from 1.0k--2.0k to 44k--147k per task while reducing mean relative error by 44\%--72\%. Despite this overhead, \tool{} generally achieves lower or comparable errors than coding agents at lower API costs. In particular, \tool{} enables GPT-6 Luna to approach the accuracy of Codex (GPT-6.1 Sol) and Claude Haiku 5.5 to approach Claude Code (Opus 5.5), both at lower costs.

\begin{figure}[t]
    \centering
    \includegraphics[width=0.9\linewidth]{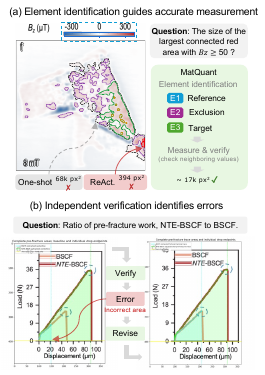}
    \caption{Examples of element-guided measurement and independent verification in \tool{} using GPT-6 Luna.}
    \label{fig:case_study}
\end{figure}

\subsection{Ablation study}

\noindent\textbf{Individual component effectiveness.}
We evaluate the effectiveness of the three key components in \tool{} on all 800 questions. We progressively add structured elements and relations, self-check during code execution, and independent verification to the harness, as shown in Table~\ref{tab:ablation}.

The improvements are more pronounced for weaker models, including GPT-6 Luna and Claude Haiku 5.5. Element-based planning helps identify the correct visual targets and organize measurements, while self-checking catches errors during code execution. Independent verification provides further gains by identifying incorrect measurements that pass internal checks. For the stronger GPT-6.1 Terra, element-based planning and self-checking have limited effects on accuracy, as the baseline already performs well. Independent verification remains useful, primarily reducing the mean and high-percentile numerical errors.

\noindent\textbf{Element-guided measurement.}
Figure~\ref{fig:case_study} (a) demonstrates how structured visual elements improve measurement accuracy on complex scientific figures. The task requires identifying the largest connected region above a magnetic field threshold. The one-shot model estimates the area visually without considering connectivity, while the ReAct coding agent guesses the red color values and incorrectly identifies the patch in the bottom-right corner. In contrast, \tool{} checks the color scale as the reference, the connected red region as the target, and neighboring regions as exclusions. It then measures the target area while checking the boundaries against the color scale, obtaining a more accurate answer.

\noindent\textbf{Independent verification.}
Figure~\ref{fig:case_study} (b) demonstrates how independent verification detects errors in code-based measurements. The initial program mistakenly includes pixels from the axis and neighboring curve, causing incorrect fracture-point detection and premature integration. The verifier identifies the incorrect area, and the agent revises the code with stricter color filtering and curve continuity checks to recover the correct fracture point.

\begin{figure}[t]
    \centering
    \includegraphics[width=0.95\linewidth]{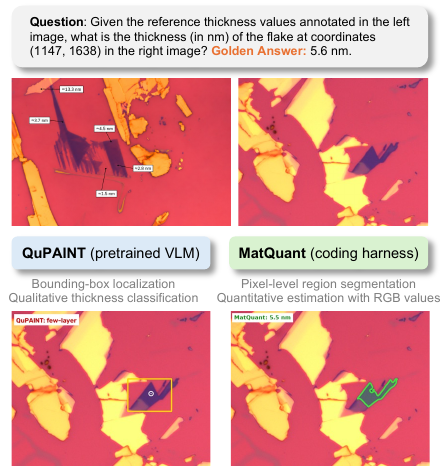}
    \caption{Comparison of a pretrained VLM QuPAINT~\cite{nguyen2026qupaint} (a) and \tool{} (b) on quantitative flake thickness measurement.}
    \label{fig:afm_case}
\end{figure}

\subsection{Case Study: Optical microscopy figure}

We further evaluate \tool{} on unpublished optical microscopy images of exfoliated two-dimensional flakes from an experimental laboratory. Flake thickness is important for material characterization and sample selection. The dataset contains nine terraces (1.5--28 nm), with ground-truth thicknesses independently measured by atomic force microscopy (AFM). These unpublished images also reduce potential training-data contamination.

Existing pretrained VLM model like QuPAINT~\cite{nguyen2026qupaint} uses bounding boxes for flake localization and qualitative classification. In comparison, \tool{} (GPT-6.1 Sol) traces the complete boundaries of irregular flakes with coding and estimates thickness from calibrated RGB values, with illumination correction. As shown in Figure~\ref{fig:afm_case}, \tool{} predicts 5.45 nm for a 5.6 nm terrace, compared with 4 nm from one-shot prediction. Across our test cases, \tool{} achieves a median relative error of 14\%, compared with 29\% for one-shot prediction. Although accuracy is limited due to sensitivity of imaging conditions, this case study demonstrates the flexibility of \tool{} for analyzing real experimental data. Such integration remains our future work.

\section{Conclusion}

We presented \bench{}, a benchmark and coding harness for quantitative figure reading in materials science. The benchmark evaluates precise numerical measurements across diverse scientific figures, with source-grounded answers and expert-validated annotations. Our harness treats figure reading as a coding task and organizes measurement into Plan, Measure, and Verify stages. Experiments show improvements in numerical accuracy across different models, reducing both average and extreme errors.
{
    \small
    \bibliographystyle{ieeenat_fullname}
    \bibliography{main}
}

\end{document}